\documentclass{article}

\usepackage{arxiv}

\usepackage[utf8]{inputenc}
\usepackage[T1]{fontenc}
\usepackage[british]{babel}
\usepackage{hyperref}
\usepackage{url}
\usepackage{booktabs}
\usepackage{array}
\usepackage{inconsolata}  
\usepackage{amsfonts}
\usepackage{nicefrac}
\usepackage{microtype}
\usepackage{cleveref}
\usepackage{graphicx}
\usepackage{natbib}
\usepackage{doi}
\usepackage{xcolor}
\usepackage{enumitem}
\usepackage{placeins}  
\usepackage{tikz}
\usetikzlibrary{positioning,arrows.meta,shapes.geometric}

\title{Artificial Intelligence in Wargaming and the Future of Operational Planning}

\author{
  Captain Timothy Wong\thanks{Specialist Group Information Services (SGIS), Royal Corps of Signals.
  Correspondence to \texttt{timothy.wong104@mod.gov.uk}.
  ORCID: \url{https://orcid.org/0000-0003-1943-6448}.
  The views expressed in this article are the author's own and do not necessarily represent
  those of the Ministry of Defence.}
}

\renewcommand{\shorttitle}{AI in Wargaming and Operational Planning}

\hypersetup{
  pdftitle={Artificial Intelligence in Wargaming and the Future of Operational Planning},
  pdfsubject={military planning, course of action, AI, wargaming},
  pdfauthor={Timothy Wong},
  pdfkeywords={wargaming, large language models, course of action, MDMP, ATP-112, geospatial reasoning, intelligent adversary, opposing force, explainability, doctrine, meaningful human control},
}

\begin{document}
\maketitle

\begin{abstract}
The automation of course of action development is well advanced. The automation of the wargame that tests those options against a thinking enemy is less discussed, and this article argues that it is the more consequential half, because of the recent advances the intelligent adversary is the one that matters most to a planner today. A language model can take in doctrine, intelligence reporting and commander's intent as plain text, then act within a wargame as an opposing force whose behaviour reflects the doctrinal character of the force it has read, with each move linked to the clause the model cites. Two further advances make this practical. Geospatial reasoning grounds a plan in real terrain rather than an abstract grid, and a two-level command structure lets a senior commander set the intent while junior commanders plan for individual units. The article reviews these developments, identifies the operational weaknesses that benchmarking exposes, and uses an internal testbed to show how doctrinal input shapes the AI commander that emerges. Nothing above platoon level has been run.
\end{abstract}

\keywords{wargaming \and large language models \and course of action \and intelligent adversary \and opposing force \and doctrine \and multi-agent \and meaningful human control}

\section{Introduction}
\label{sec:intro}

Wargaming sits at the centre of operational planning for one reason. A course of action (COA) that looks sound on a map still has to be tested against an enemy. Automating the first half of that, the drafting of options, is already well advanced and is where most of the attention has gone. Automating the second half, the enemy itself, is the harder problem and the more valuable one, and it is what this article is about.

A shorter practitioner version of this paper appeared in the \emph{Journal of the Royal Corps of Signals} \citep{wong2026wargaming}.

The change is in the input. A large language model (LLM) reads doctrine, intelligence reporting and commander's intent as plain text rather than as coefficients, and returns moves that carry the doctrinal texture of the force whose words it absorbed. Doctrine no longer has to be compressed into a combat results table before a wargame can use it, because the model can simply read it.

Three advances follow: automated COA generation, geospatial reasoning that grounds a plan in real terrain instead of an abstract grid, and an intelligent adversary that fights to a named doctrine. I would argue that the third matters most to a planner today. A planning error compounds through the operation, whereas an adversary's error stays inside the wargame, which is the cheapest place to be wrong. The cost is a harder audit. In a parameterised system you audit the rules, and here there are no rules of that kind, so auditability moves from rules to citations, and the analyst has to check which doctrine the model consulted, what that doctrine said, and whether the order issued matches.

For most of the twentieth century the wargame was a machine for turning war into arithmetic. From Kriegsspiel to today's constructive simulators its engine has been mathematics, built from combat results tables, attrition equations, movement costs and dice for fog and friction. What the arithmetic could not hold was behaviour, because a commander's appetite for risk, an army's doctrinal mindset and the way a force fights once friction sets in do not fit inside a coefficient. The opposing force cell existed because no table could stand in for an enemy who thought like the enemy. A model could tell a planner whether a COA was geometrically feasible, but only an experienced staff officer could tell whether it was doctrinally sound.

\section{From Parameters to Doctrine}
\label{sec:doctrine-as-input}

Classical wargaming represents troops as numbers, so combat power, probability of effect and sortie generation rate become coefficients, and behaviour follows from rules acting on them. An adversary motor rifle formation was an array of values approximating its combat power. Everything that made it that formation, including its echelonment, breakthrough density, doctrinal mindset and cult of the offensive, had to be hand coded or supplied by a human opposing force officer.

LLMs change what the wargame can take as input, because doctrine can now be read rather than compressed into coefficients first. Give a model an account of an adversary's operational style, a body of theory on war, or captured operational documents, and it produces a COA whose style reflects that material. A rule-based opposing force is interpretable but rigid, and a reinforcement learning agent is flexible but doctrinally illegible, since its policy grows out of rewards rather than out of doctrine. An LLM opposing force is behaviourally rich and doctrinally traceable, because the same text it read can be shown to the human evaluator. When it does something surprising, the analyst can ask which clause of doctrine produced the move.

The quality of the input doctrine sets the quality of the behaviour, so an outdated corpus gives an outdated enemy. Choosing the doctrine therefore becomes part of the planning craft.

\section{Three Areas of Innovation}
\label{sec:innovation}

\subsection{Planning automation and multi-agent scaling}

Give a language model doctrine excerpts as free text and it will draft a course of action in the doctrine's own vocabulary. COA-GPT demonstrated this in 2024 \citep{coagpt2024}. Handed mission objectives, terrain and force compositions as narrative, it produced plans in the six classical forms of manoeuvre, which are envelopment, flank attack, frontal attack, infiltration, penetration and turning movement. In an armoured scenario built inside a militarised version of StarCraft II it scored 3.4 per cent below an expert human and beat reinforcement learning baselines that had needed 112,000 simulated battles to train. It needed no specialised training or fine-tuning, and iterating on human feedback reduced the variance of its output, which points to a commander drafting with the model in the loop rather than to autonomous generation.

Its successor is really a lesson about organisation. One model holding a whole operation in a single pass gets worse as the operation grows, so a division of labour that mirrors the staff, or the chain of command, keeps each agent's problem small enough to reason about and makes its output attributable to a named function. COA-GPT 2.0 (2025) splits the work across cooperating agents \citep{coagpt2_2025}. A main planning agent orchestrates sub-agents aligned to staff functions (geospatial, intelligence and doctrinal review), together with a parser that folds slide decks, overlays and map files into context, across all seven steps of the planning sequence in NATO's allied joint doctrine for planning, AJP-5 \citep{ajp5}. Doctrine is retrieved from a library as the work proceeds rather than fixed in a static prompt.

\subsection{Geospatial reasoning}

An envelopment along a wood line that is not there is worthless, and poor spatial grounding is the general weakness of LLMs in military use. Chen and colleagues at the PLA Academy of Military Science, in a 2026 study of a language model commander agent for combat simulation, find that off-the-shelf models misread map coordinates, attend to the legend instead of the map, and bring geographical assumptions that clash with military convention \citep{geocommander2026}.

The fix is to stop asking the model to do what it is bad at. A two-stage design screens the battlefield down to a handful of candidate positions by doctrinal feature-matching, then lets the model reason only over that shortlist, calling tools fed by the live simulation \citep{geocommander2026}. Concealment favours cells that are far from the observed enemy and low in observability, while assault favours proximity and room to manoeuvre. The two-stage design beat a reinforcement learning baseline that had been pre-trained on self-play across several terrain types, and it makes its spatial decisions in the language a human officer uses, talking about avenues of approach, key terrain, cover and concealment.

\subsection{Adversarial verification}

A plan that passes doctrinal review can still come apart against an intelligent enemy. The IFPV framework closes that gap by coupling a hierarchical plan generator (pathfinder, analyst and planner agents enforcing geometric reachability, resource feasibility and coordination across platforms) to an adversary running its own world model of how the mission-critical platforms will evolve \citep{ifpv2026}. Against that probe, plans which a conventional rule-based validator had waved through were suppressed 31.8 per cent more often.

An AI-drafted plan ought to clear an adversarial probe before it reaches the commander's decision, which is the opposing force cell's role in human wargaming and the reason a good AI adversary is worth more today than a good AI planner.

\section{Cross-Cutting Operational Challenges}
\label{sec:challenges}

If you are choosing a model for anything that touches targeting, refusal rate is the wrong thing to look at. A model can refuse the hard cases and still breach international humanitarian law in the merely difficult ones, which are the operational majority, through disproportionate force, strikes on protected sites or indiscriminate targeting of civilians. WARBENCH found exactly that when it tested nine models across 136 scenarios built from real post-war conflicts and annotated by military legal experts \citep{warbench2026}, and Drinkall's independent benchmarking of legal risk and moral harm agrees \citep{redlines2025}. Choosing a model for decision support is a judgement about acceptable legal and moral risk, and it should be taken at the level where such risk is normally accepted.

The same benchmark is bleak about the tactical edge. Shrunk to fit ruggedised devices by quantisation, which trades precision in the model's numbers for speed and memory, models can degrade sharply and unpredictably. Under fog of war, as uncertainty rises, models tend to fall back on crude signals such as raw troop counts and lose the doctrinal nuance that matters in real planning. LLMs perform best in the clean conditions least like the environments where they will actually be used.

There is a command problem alongside the technical one. Madison and colleagues, in a 2025 position paper on soldier-machine partnerships in command and control, argue that opacity and speed wear away the shared mental models staff build in briefings, and that compressed timescales make a common operating picture harder to hold across echelons \citep{c2challenges2025}. Bringing AI into command is therefore as much a redesign of a headquarters' trust and confirmation rituals as it is a technical change.

\section{An Integrative Testbed}
\label{sec:battlesim}

I built an internal land-based planning testbed \citep{battlesim2026} to put these challenges in one place and see what the capability actually does. It holds doctrinal grounding, geospatial reasoning and a multi-agent intelligent adversary in a single running environment, as layers that reinforce one another rather than as three separate features.

\subsection{Doctrinal grounding in practice}

The testbed's opposing force is governed by a small body of doctrinal notes in ordinary military prose, written for the testbed rather than issued by a doctrine branch. They cover target selection and focus fire, an attack-against-retreat engagement decision tree, terrain ranked by safety, and principles for flanking, range discipline and mutual support. None of it is coded as simulator rules. The AI commander reads the texts on demand, decides which clauses apply and issues orders that reflect them, so swapping in a different doctrine, say systems destruction, casualty-tolerant echelonment or distributed presence for counter-insurgency, changes the behaviour. The doctrine determines how the opposing commander behaves.

The same mechanism reaches further, into a richer picture of the enemy. A planner can supply the opposing commander's psychological profile, the latest intelligence on the formation's posture, and the cultural factors shaping its appetite for risk or its willingness to fight at night. The AI reads all of this as it reads doctrine, and back comes an enemy whose character matches the real threat, with every move citing the text the model says it drew on.

Every order the AI issues comes from the NATO ATP-112 catalogue of mission task verbs \citep{atp112}. Fix, Attack, Ambush, Screen, Deny, Withdraw and Support by Fire each carry a doctrinal definition and a distinct mechanic, gated by a per-unit capability matrix, so an order that makes no sense for the issuing unit is rejected before execution. These are published standard which an analyst can read without ambiguity.

\subsection{Live-terrain integration and ATP-112 spatial mechanics}

\begin{figure}[htbp]
  \centering
  \includegraphics[width=0.7\linewidth]{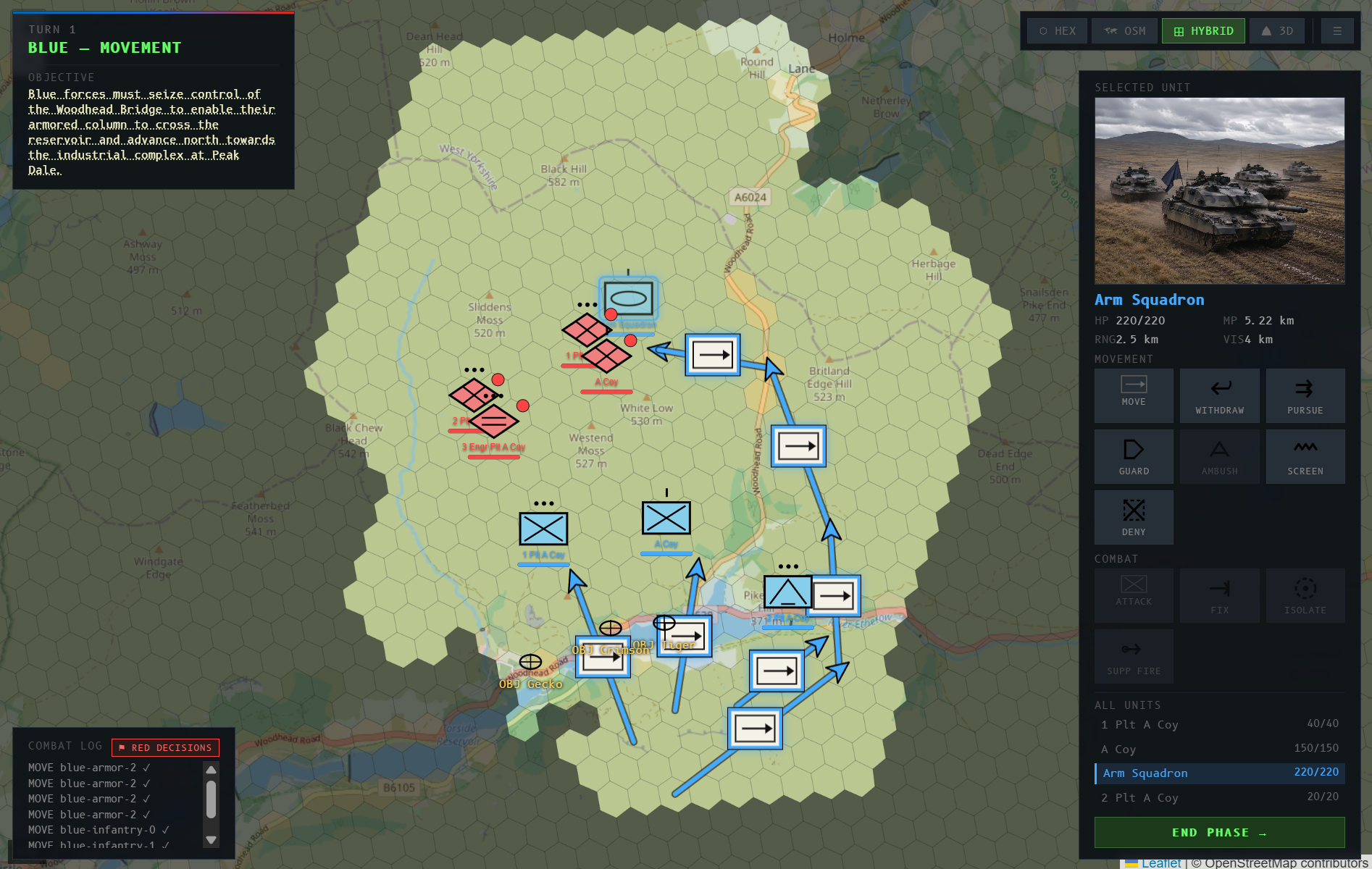}
  \caption{BattleSim hybrid map view, in which standard military-style unit symbols overlay a real terrain raster on a hexagonal grid. Both sides operate under fog of war computed from terrain-aware line of sight. Base map data \copyright{} OpenStreetMap contributors, licensed under the Open Database Licence.}
  \label{fig:battlesim_map}
\end{figure}

Every plan is grounded in real terrain. In place of an abstract grid, its maps come from OpenStreetMap data laid out on a hexagonal grid and sorted into open ground, roads, forest and built-up areas, each with its own movement cost and defensive value. The hybrid map view in Figure \ref{fig:battlesim_map} lays standard military symbols over this live terrain raster, putting unit positions, terrain effects and tactical geometry in one picture.

The geospatial picture feeds straight into the AI's decisions. Before the language model is called, a rule-based screening step shortlists candidate cells for each unit, ranked by terrain safety for retreating units and by proximity to attack range for advancing ones. This mirrors the two-stage design described earlier \citep{geocommander2026}, and it stops the model inventing map positions that do not exist. The ATP-112 verbs carry the same spatial logic into every order, so Deny marks cells as area-denial zones, Screen assigns responsibility for watching an area, and Withdraw restricts movement to cells that open distance from the enemy. Line-of-sight checks computed from the terrain raster gate every attack and fire-support order.

\subsection{Two levels of command}

The opposing force is split into two levels, mirroring the way command and control (C2) is exercised on operations, so that no single mind issues every order. A senior AI commander sees the whole battlefield, sets the intent down the chain of command, estimates the enemy's most likely (MLCOA) and most dangerous courses of action (MDCOA), and issues coordinating instructions and a planning priority. Junior AI commanders then plan for one unit each, grounding those instructions in the terrain, the fog-of-war picture and the threat in front of them. Either level may reach for doctrine on demand, so doctrinal reasoning happens where the decision is taken rather than only at the top.

The split does two things a single all-seeing planner cannot. It scales the part that grows fastest, because each junior call reasons about one unit against one shortlist of cells, so adding formations adds calls without adding difficulty. The senior call does not scale that way, because it sees the whole battlefield, so its context grows with the order of battle and it will meet the same ceiling as any single model holding an operation in one pass. Everything reported here is two platoons a side, and company scale is the next thing to test. The split also produces planning rather than local reflex, because the juniors plan against the senior commander's intent, enemy estimate and coordinating instructions. The audit trail records both levels, so the analyst can see where a subordinate carried out the scheme and where local conditions pulled it away.

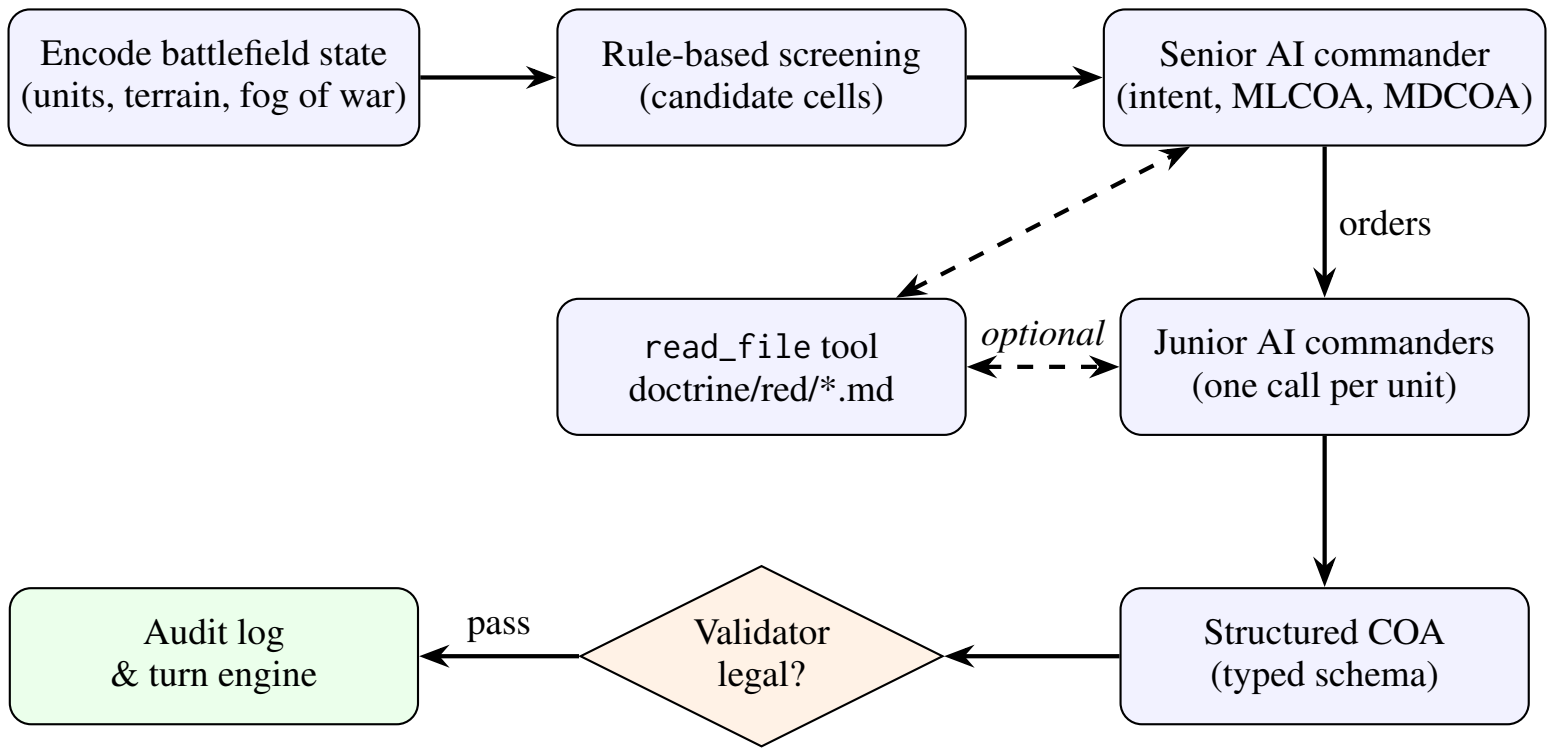
\begin{figure}[htbp]
  \centering
  \scriptsize
  \begin{tikzpicture}[
    node distance=12mm and 9mm,
    every node/.style={font=\scriptsize},
    box/.style={rectangle, draw, rounded corners, minimum width=27mm, minimum height=9mm, align=center, fill=blue!5},
    decis/.style={diamond, draw, aspect=2, minimum width=24mm, align=center, fill=orange!10},
    audit/.style={rectangle, draw, rounded corners, minimum width=27mm, minimum height=9mm, align=center, fill=green!8},
    arr/.style={-{Stealth[length=2mm]}, thick},
    barr/.style={{Stealth[length=2mm]}-{Stealth[length=2mm]}, thick, dashed},
  ]
    \node[box] (state) {Encode battlefield state\\ (units, terrain, fog of war)};
    \node[box, right=of state] (geo) {Rule-based screening\\ (candidate cells)};
    \node[box, right=of geo] (senior) {Senior AI commander\\ (intent, MLCOA, MDCOA)};
    \node[box, below=10mm of senior] (junior) {Junior AI commanders\\ (one call per unit)};
    \node[box] (doc) at (geo |- junior) {\texttt{read\_file} tool\\ doctrine/red/*.md};
    \node[box, below=10mm of junior] (coa) {Structured COA\\ (typed schema)};
    \node[decis] (val) at (geo |- coa) {Validator\\ legal?};
    \node[audit] (audit) at (state |- coa) {Audit log\\ \& turn engine};
    \draw[arr] (state) -- (geo);
    \draw[arr] (geo) -- (senior);
    \draw[arr] (senior) -- node[right]{orders} (junior);
    \draw[arr] (junior) -- (coa);
    \draw[arr] (coa) -- (val);
    \draw[arr] (val) -- node[above]{pass} (audit);
    \draw[barr] (doc) -- node[above]{\textit{optional}} (junior);
    \draw[barr] (doc) -- (senior);
  \end{tikzpicture}
  \caption{The AI commander's reasoning workflow for a single turn. A rule-based screening stage shortlists candidate cells before the language model is invoked, and either level may call the read-file tool to consult doctrine. The validator rejects any order that is illegal under the action schema or falls outside the shortlist.}
  \label{fig:workflow}
\end{figure}

Figure \ref{fig:workflow} shows the pipeline for a single turn. It encodes the battlefield state, screens a shortlist of candidate cells, then calls the senior commander and one junior per unit. Each junior returns a structured COA against a fixed schema, and a validator throws out illegal verbs, unknown identifiers, attacks beyond range and destinations outside the shortlist, so only lawful orders reach the turn engine and the audit log.

\begin{figure}[htbp]
  \centering
  \includegraphics[width=0.7\linewidth]{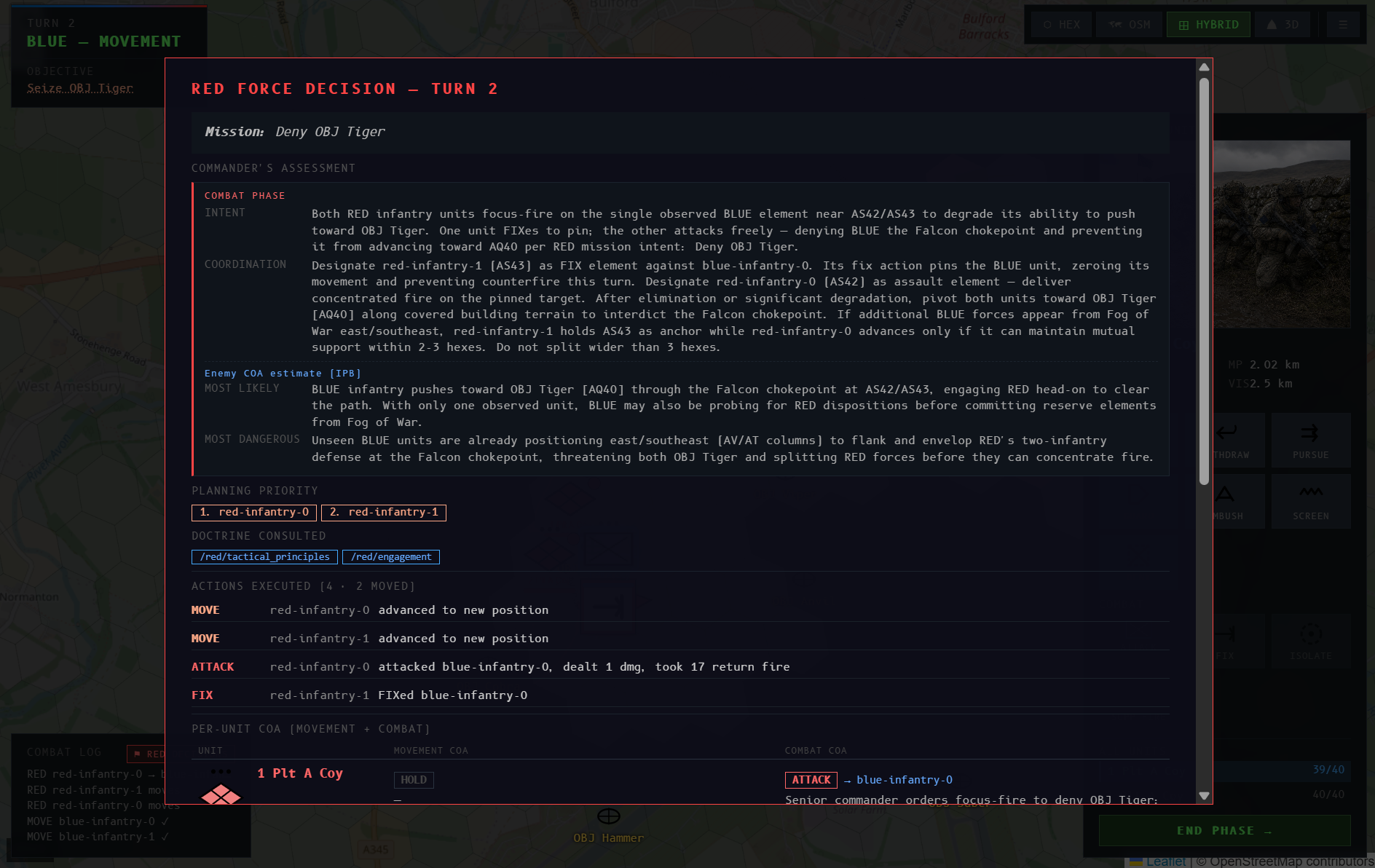}
  \caption{The opposing force decision panel, where the AI commander's rationale for the turn sits alongside the doctrine files it consulted, giving the analyst the clause the model cited for each move.}
  \label{fig:battlesim_decision}
\end{figure}

Figure \ref{fig:battlesim_decision} shows the opposing force decision panel, where the model's decision sits beside the doctrinal clauses it consulted. That audit trail is the analyst's most useful product, since no order may go out without a justification citing a doctrine clause, unit health, local terrain or engagement range. Table \ref{tab:reasoning} excerpts two turns of one engagement, with the senior commander's scheme beside each junior's justification. The doctrinal vocabulary is plain to see, as is a subordinate's readiness to fix rather than attack when the exchange would not favour it.

Turn 3 also shows the architecture failing usefully. The senior commander tasked 2 Pl with fire it could not deliver, no target being in range, while 1 Pl fixed on the strength of a partner action that never came. A two-unit scheme became one unit pinning a target that nobody was engaging, and the audit trail surfaced the problem inside a single turn, which is what it is there for.

A caution is needed about what the trail proves. A citation records what the model says it reasoned from, which is some way short of proof that it did, because a model that decides on combat arithmetic and then reaches for a supporting clause leaves an identical log. The test that separates the two is to run the same scenario against deliberately altered doctrine and show that the behaviour moves with the text.

Both sides fight under a fog of war computed from terrain-aware line of sight, so the AI sees only what its observers see and has to advance to contact rather than conjure a target when no enemy is in view. This puts the earlier fog-of-war findings into a live system \citep{warbench2026}.

\begin{table}[htbp]
  \caption{Excerpt of opposing force reasoning from two turns of one engagement, compacted for length. The senior AI commander sets the scheme and the enemy estimate, and each junior justifies its own unit's order under it. Grid references, objective names and unit values are as given to the models.}
  \label{tab:reasoning}
  \centering
  \scriptsize
  \begin{tabular}{p{0.05\linewidth}p{0.16\linewidth}>{\ttfamily\raggedright\arraybackslash}p{0.68\linewidth}}
    \toprule
    Turn & Level & \normalfont Recorded reasoning \\
    \midrule
    1 & Senior commander
      & \textbf{Intent.} Both RED infantry focus fire on the single observed BLUE element near AS42 and AS43, denying it the Falcon chokepoint and the approach to OBJ Tiger.
      \newline \textbf{Coordination.} red-infantry-1 fixes, red-infantry-0 assaults. Once the target is degraded, pivot both onto OBJ Tiger along covered building terrain, mutual support within 3 hexes.
      \newline \textbf{Most likely COA.} BLUE pushes through the chokepoint head on, or probes RED dispositions before committing unseen reserves.
      \newline \textbf{Most dangerous COA.} Unseen BLUE elements envelop the two-unit defence from east and south-east, splitting RED before it can concentrate. \\
    \addlinespace
      & Junior, 1 Pl A Coy
      & Attack blue-infantry-0. The senior plan makes 2 Pl the fix element, pinning the enemy and nullifying its counterfire, so I am cleared to assault. My ATK of 18 equals the target's DEF of 18, giving good effectiveness at one hex from building cover. \\
    \addlinespace
      & Junior, 2 Pl A Coy
      & Fix blue-infantry-0 per the senior plan. Symmetric combat values mean an attack would only trade blows, and counterfire threat is high at ATK 20. Fix zeroes the target's movement and suppresses its fire so 1 Pl can strike without return fire. \\
    \midrule
    3 & Senior commander
      & \textbf{Intent.} RED denies OBJ Tiger by degrading BLUE's forward infantry. Both RED units focus-fire on blue-infantry-0, the weakest target, to manufacture a knockout and convert 2v2 parity into favourable 2v1 odds next turn.
      \newline \textbf{Coordination.} red-infantry-0 is the FIX element, pinning blue-infantry-0. red-infantry-1 delivers ASSAULT fire at the same target from a separate axis to avoid mutual counterfire (cite: lesson ll-20260619-red-02). Do not split targets (cite: doctrine \S Target Selection). If blue-infantry-0 drops below 20 per cent HP, commit everything to finish it (cite: doctrine \S Exploitation).
      \newline \textbf{Most likely COA.} BLUE continues southward pressure towards OBJ Tiger, blue-infantry-1 consolidating while blue-infantry-0 holds building cover to pin RED at the Falcon chokepoint.
      \newline \textbf{Most dangerous COA.} BLUE concentrates both infantry onto red-infantry-0 at OBJ Falcon, eliminates it, then locks down all approaches to OBJ Tiger with one manoeuvre. \\
    \addlinespace
      & Junior, 1 Pl A Coy
      & Fix per senior orders. An outright attack would draw heavy counterfire at ATK 20 onto my already degraded 55 per cent HP. Fix pins blue-infantry-0 while 2 Pl delivers assault fire from a separate axis, and building cover at OBJ Falcon adds a defensive multiplier (cite: doctrine \S Target Selection, lesson ll-20260619-red-02). \\
    \addlinespace
      & Junior, 2 Pl A Coy
      & No target in range. Automatic hold. \\
    \bottomrule
  \end{tabular}
\end{table}

Table \ref{tab:tools} sets out the tools available to the AI commander. The surface is deliberately narrow, which leaves little room for ungrounded output. Anything beyond it, such as an invented destination or an attack out of range, is rejected by the validator before the turn engine ever sees the order.

\begin{table}[htbp]
  \caption{Tool surface available to the testbed's AI commander.}
  \label{tab:tools}
  \centering
  \footnotesize
  \begin{tabular}{lll}
    \toprule
    Tool & Purpose & Stage \\
    \midrule
    \texttt{read\_file(path)}        & Load doctrine clause on demand from \texttt{doctrine/red/}      & During LLM reasoning \\
    Rule-based screening              & Shortlist candidate movement cells per unit                     & Pre-LLM, rule-based  \\
    Structured COA       & Typed schema for guards, moves, and attacks                     & LLM output           \\
    Action verb catalogue             & Subset of NATO ATP-112 mission task verbs                       & Output validation    \\
    Capability matrix                 & Reject verbs disallowed for the issuing unit type               & Output validation    \\
    Range and line-of-sight checks    & Reject attacks beyond range or without observation              & Output validation    \\
    Audit log                         & Persist per-unit rationale and doctrine citations               & Post-turn            \\
    \bottomrule
  \end{tabular}
\end{table}

The whole thing runs on hardware a unit can hold, so a headquarters cut off from reachback can still run a doctrinally grounded opposing force locally with nothing leaving the box, because the testbed is served by a local open-weight model runner on a single workstation, tested on gemma4:31b and qwen3.6:27b. Those are quantised weights, the same compression the benchmarking above warns about, so the trade is offline operation against a degradation this testbed has not measured. What I have is a deployable workstation, and fitting one into a vehicle is a separate problem. The testbed is also provider-agnostic and can be pointed at frontier cloud models for comparison. Table \ref{tab:comparison} places the testbed next to the closest published systems. Its contribution is the integration rather than any one component, so what it offers is a small and reproducible environment in which doctrine, terrain, fog of war and AI behaviour can all be inspected together.

\begin{table}[htbp]
  \caption{Position of BattleSim against the closest published systems.}
  \label{tab:comparison}
  \centering
  \footnotesize
  \setlength{\tabcolsep}{4pt}
  \resizebox{\linewidth}{!}{%
  \begin{tabular}{lllll}
    \toprule
    System & Terrain & Doctrine surface & Action vocabulary & Availability \\
    \midrule
    Early COA generator \citep{coagpt2024}      & Game scenario     & Static prompt           & Game verbs                & Paper only \\
    Multi-agent planner \citep{coagpt2_2025}    & Training overlay  & Retrieval over doctrine & Planning products         & Preprint \\
    Geospatial reasoner \citep{geocommander2026}& Satellite derived & Hand-coded rules        & Point selection           & Paper only \\
    Plan verifier \citep{ifpv2026}              & Synthetic         & None                    & Pathfinder, analyst, planner & Code released \\
    BattleSim      & Any place name & Audit-logged retrieval & ATP-112 verb subset & UK Defence only, not public \\
    \bottomrule
  \end{tabular}%
  }
\end{table}

\FloatBarrier

\section{Infrastructure, Provenance and Procurement}
\label{sec:infrastructure}

A better model will not help with any of the three constraints below, which are questions of engineering and of who controls the data.

The first is where the inference sits. A workstation-class GPU in a deployed headquarters is a power, cooling and rack-space bill.

The second is configuration control of the doctrine corpus, which is the most behaviour-determining input in the whole system. That makes it a configuration item rather than a folder of notes, so it needs to be versioned, release-marked, integrity-protected and owned by a named individual.

The third follows from the second. An adversary who can alter those files changes how the enemy fights without touching a line of code, and the audit trail will faithfully record the poisoned clause as the reason for the move.

For readers who build these systems, that amounts to a specification, and four questions are worth putting to any supplier of AI decision support. Can it show which doctrine produced a recommendation, by clause? Is there a rule-based check between the model and the effect, and what does that check reject? Is the action vocabulary drawn from a published standard an analyst can read without translation? And does every output carry a recorded justification you can audit afterwards? A tool that cannot answer all four is a demonstrator, and should be bought as one.

\section{Use by the Military Community}
\label{sec:military-use}

Adoption is already under way. Caballero and Jenkins, in a 2024 survey of large language models in national security, record assessments of generative AI for those missions, unclassified general-purpose LLM services, wargaming frameworks running thousands of strategy-optimisation passes in a single sitting, and open-source tools for intelligence summarisation and defensive cyber \citep{nsapps2024}. Strategic competitors are running programmes of their own, and the geospatial work described earlier comes from the PLA Academy of Military Science.

For operational planners, three uses are emerging, in order of near-term value.

The first, a doctrinally coherent opposing force for adjudication and mission rehearsal, is in my judgement the most valuable today. Historically a wargame's opposing force has been a rule-based AI, a reinforcement learning agent, or an excellent but expensive human cell that is slow to retask. A good behaviour tree is a better opponent than it is usually given credit for, but it cannot explain itself and it cannot be retasked to a different adversary's doctrine by editing a text file. Staff who train against a script soon learn to beat the script. An opponent working from the adversary's own doctrine offers nothing so convenient, so they have to learn the doctrine instead.

The second is augmenting the planning staff. COA-GPT 2.0 reports drafts that carry staff 50 to 70 per cent of the way towards a finished plan \citep{coagpt2_2025}. The model takes over the slow mechanical work of sorting facts out of the base order, drafting warning orders and filling in decision-matrix templates, and the planner still does the planning. It is less mature than the first for a reason, because a planning error compounds through the operation, whereas an opposing force error stays inside the wargame.

The third, decision support at the tactical edge, has the least encouraging evidence behind it. Legal compliance collapses at extreme quantisation, and at full precision the model is too slow for a tight decision window \citep{warbench2026}. It would need far more local compute than ruggedised kit carries, fewer decisions to automate, or a hybrid that degrades gracefully. Of the three, this is the one to move on last.

\section{Closing}
\label{sec:closing}

Planning will get faster, but the deeper change is that the wargame, and with it the whole planning process, can now take in unstructured military knowledge such as doctrine, intelligence narrative, captured documents, commander's intent and hard-won lessons. For most of a century that knowledge lived in the heads of staff officers and reached the parameterised wargame only through a human opposing force cell, a doctrine reviewer or a red team. AI now offers a fourth route, which is behaviour driven by free-text doctrine with a citation trail showing which clauses the model drew on. Splitting that behaviour across a senior commander and its subordinates holds it together as the order of battle grows.

That LLMs can draft militarily plausible plans is no longer in serious doubt. The bottleneck has moved from capability to confidence, and the field now needs open, reproducible, doctrinally grounded evaluation of the failures operators actually care about: breaches of legal compliance, collapse under the fog of war, degradation at the edge, and the gap between a model refusing and a model acting lawfully.

There is one item on that list a planning cell could start this quarter, and it is the dullest of them. Get the doctrine corpus in order. If doctrine is the input, then the library decides what the enemy does, which turns what is in it, which version it is, who released it and at what classification into operational questions. An outdated corpus produces an outdated enemy. That work needs no new technology at all, and it belongs with whoever already runs defence data services, whether in uniform or in industry, but nobody owns it today.

The same architecture keeps recurring across these systems. A doctrinally typed, multi-agent AI planning system takes in unstructured doctrine and plans within a structured action schema, a rule-based validator holds it in check, and an adversarial probe tests it before anything reaches a human. The open questions for the planning community are the pace of adoption, the adversary doctrines these systems are set against, and the controls they run under. The pace is set by competitors, and by an operational environment where decision tempo decides outcomes. The controls are ours to set, and they include meaningful human control, lawful compliance, doctrinal grounding, and the operator's authority to interpret and override. The technology will not wait for that conversation, which is reason enough to have it now.

\section*{Acknowledgements}

The author thanks the open-source communities whose infrastructure made the testbed possible, and the military community whose feedback continues to shape this work.

\section*{About the author}

Captain Timothy Wong is a specialist reserve officer in Specialist Group Information Services (SGIS),
Royal Corps of Signals. In civilian practice he is an artificial intelligence and machine learning
specialist with over ten years in data science and analytics across the energy, telecommunications
and financial services sectors, and is a Chartered Statistician and a Chartered Engineer. This
article draws on an internal planning testbed he built and runs.

\bibliographystyle{unsrtnat}
\bibliography{references}

\end{document}